\documentclass[journal,10pt]{IEEEtran}

\usepackage{amsmath,amssymb,amsfonts}
\usepackage{graphicx}
\usepackage{booktabs}
\usepackage{array}
\usepackage{url}
\usepackage[hidelinks]{hyperref}
\usepackage{tikz}
\usetikzlibrary{arrows.meta,positioning,fit,backgrounds,calc}
\usepackage{balance}

\graphicspath{{figures/}}

\newcommand{\E}{\mathbb{E}}
\newcommand{\Var}{\mathrm{Var}}
\newcommand{\Cov}{\mathrm{Cov}}
\newcommand{\KL}{\mathrm{KL}}
\newcommand{\FI}{I}
\newcommand{\LFI}{J}
\newcommand{\thh}{\hat{\theta}}
\newcommand{\argmax}{\operatorname*{arg\,max}}

\begin{document}

\title{Two Roads, One Ruler: A Fisher-Information Perspective on
Statistical and Learning-Based Approaches to Image Recognition}

\author{Zeyu Tao, Jinxin Huang, and Jianting Feng%
\thanks{The authors are with the School of Electronics and Information
Engineering, Tongji University, Shanghai, China (e-mail:
2631761@tongji.edu.cn; 2631766@tongji.edu.cn; 2610877@tongji.edu.cn).}}

\markboth{Two Roads, One Ruler}%
{Tao, Huang, and Feng: Two Roads, One Ruler}

\maketitle

\begin{abstract}
Conventional statistical signal processing and modern deep learning are usually
taught as two separate subjects, and the success of learned classifiers is often
read as a refutation of the classical theory. We argue instead that they are two
ways of choosing a probability model, and that the Fisher information is the
single ruler by which both are measured. Read as an estimation statement it gives the
Cram\'er--Rao inequality; read as a decision statement it gives the
matched-filter separation $d'$ and the error $Q(d'/2)$; the two readings are the
same quadratic form. The first road assumes the probability model: with Gaussian
class-conditional densities the optimal detector is a fixed template, and the
entire classifier is ten mean images and one covariance matrix. The second road
learns the representation: cross-entropy training provably recovers the
posterior, a single neuron recovers the matched filter, and the network reshapes
the data until the same ruler reads a larger separation. We measure both roads
with the same instrument on handwritten digits. The matched filter separates the
$45$ class pairs by $d'=3.95$ on average and delivers $4.05\%$ pairwise error
against a predicted $3.97\%$; a small convolutional network separates them by
$d'=6.48$ and delivers $0.28\%$ against a predicted $0.13\%$---the same formula,
read on a larger separation. The learned road succeeds by reshaping the
representation; the classical road's ceiling is set by its assumed manifold.
Finally we show how
the ruler can be read \emph{inside} a network, layer by layer: after training,
the linear Fisher information reaching the output rises from $0.8\%$ to $96.6\%$
of the input value, and the estimator comes
within $1.9\%$ of the Bayes risk.
\end{abstract}


\section{Introduction}
An image arrives at a sensor and a label is required. Two fields have addressed
this problem. Statistical signal processing formalised it a century ago
as a decision problem and produced closed-form optima, bounds and optimal tests
\cite{fisher1925,neyman1933,cramer1946,rao1945,kay1993}. Machine learning has in
the last decade produced systems whose accuracy no hand-designed pipeline
approaches \cite{krizhevsky2012,lecun2015,he2016}. The success of the second is
often read as a refutation of the first.

An engineer who has taken both courses is left with a concrete puzzle. The
matched filter is, by theorem, the optimal detector for a known signal in
Gaussian noise. Yet on handwritten digits a matched filter reaches $82.6\%$
while a small convolutional network reaches $98.0\%$. Nothing in the theorem is
wrong. What is missing is an account of \emph{where the theorem stops}, and of
what the network does that the theorem does not forbid.

We give that account here, from a Fisher-information perspective. Our thesis is
that the two roads are two ways of choosing a probability model, and that one
ruler---the Fisher information---measures both. The ruler has two readings. Read as an estimation
statement it is the Cram\'er--Rao bound: the variance of \emph{any} estimator is
at least $1/I$. Read as a decision statement it is the matched-filter separation
$d'$: for two Gaussian classes with equal covariance, the optimal error is
$Q(d'/2)$, and $d'^{2}$ is exactly the Fisher information of the location family
along the direction that separates the classes. Estimation and detection are two
faces of one quantity, which is why one number can be used to compare a template
and a network.

The two roads differ in what they fix and what they learn.

\emph{Road one assumes the manifold.} A Gaussian model says that each class is a
single elliptical blob. Fitting it is a projection of the data onto a
finite-dimensional family of densities, and the residual of that projection is
the model mismatch. Everything afterwards is exact: the Bayes rule, the
likelihood-ratio test, the matched filter, the whitening, the error probability.
And everything afterwards is bounded by what the projection kept.

\emph{Road two learns the manifold.} A network does not model the density at all.
It parameterises the posterior directly; cross-entropy training provably
recovers it; and the hidden layers reshape the data until a \emph{linear}
read-out separates the classes. The ruler is not violated---a deterministic map
cannot create information about a continuous parameter---but the part of the
information that a linear read-out can reach, which is what a classifier
actually uses, is raised from a small fraction to nearly all of it.

Three statements summarise the argument, and each is checked numerically.

\emph{Thesis one.} The ceiling of classical recognition is set by the assumed
manifold, not by the data. On a pair of classes with identical means and
identical variances, every Gaussian classifier reports essentially no separation
($d'=0.003$) and delivers about $50\%$ error, while the true likelihood-ratio
test delivers $7.7\%$ and a learned map delivers $7.8\%$
(Section~\ref{sec:toy}).

\emph{Thesis two.} Learning is the reshaping of the representation, and it is
measurable. On two entangled classes the same ruler reads $d'=2.6$ in the input
space and $d'=4.0$ in the learned representation, and the error falls from
$12.9\%$ to $1.1\%$ (Section~\ref{sec:learned}).

\emph{Thesis three.} Under the ruler, the two roads are two points on one scale.
On MNIST the matched filter and a small CNN are described by the same formula; the
CNN simply reads a larger separation, and its error is smaller by about the
amount the formula predicts (Section~\ref{sec:audit2}).

The final part turns the ruler inward. Fisher information needs a density, and
the density of a hidden layer is unknown. We show how to measure it anyway---a
linear surrogate lifted by random embedding---and what the measurement reveals
about a trained estimator: the information reaching the output rises from
$0.8\%$ at initialisation to $96.6\%$ after training, the output depends on the
data effectively only through a sufficient statistic, and the error sits within
$1.9\%$ of the Bayes risk (Section~\ref{sec:inside}).

\section{The Ruler}
\label{sec:ruler}
The argument rests on one definition, the Fisher information, and on the
inequalities it obeys. We state the definition and read it in the two settings
this paper compares: estimation and detection.

\subsection{The Score and the Definition}

Let $p(x;\theta)$ be a parametric family and
\begin{equation}
s(x,\theta)=\partial_{\theta}\ln p(x;\theta)
\end{equation}
its \emph{score}. The Fisher information is the energy of the score,
\begin{equation}
\FI(\theta)=\E\!\left[s(x,\theta)^{2}\right].
\label{eq:fi}
\end{equation}
Three equivalent forms of \eqref{eq:fi} are useful.

\emph{(i) Variance of the score.} Since $\int p\,dx=1$ for every $\theta$,
differentiation under the integral gives $\E[s]=0$, hence
$\FI=\Var(s)$. The score is the sensitivity of the distribution to the
parameter; the information is its spread.

\emph{(ii) Curvature of the log-likelihood.} Differentiating $\int p\,dx=1$
twice gives $\E[\partial_{\theta}^{2}\ln p]=-\FI$, so
\begin{equation}
\FI(\theta)=\E\!\left[\partial_{\theta}^{2}\big(-\ln p(x;\theta)\big)\right].
\label{eq:curv}
\end{equation}
A sharp likelihood peak means that a small displacement of the parameter
already makes the observed data improbable---which is precisely what it means
for the parameter to be well localised.

\emph{(iii) Metric of the statistical manifold.} Expanding the
Kullback--Leibler divergence between neighbouring members of the family,
\begin{equation}
\KL\!\big(p_{\theta}\,\|\,p_{\theta+\delta}\big)
=\tfrac{1}{2}\,\FI(\theta)\,\delta^{2}+\mathcal{O}(\delta^{3}),
\label{eq:kl}
\end{equation}
so $\FI$ is the second-order coefficient of the divergence: the metric tensor
of the manifold of distributions \cite{amari2000}. This is the reading that
makes ``model mismatch'' a geometric statement: a parametric family is a
surface in the space of distributions, and fitting it is a projection onto that
surface (Section~\ref{sec:geom}).

One consequence of the logarithm is worth isolating, because it explains the
$\sqrt{n}$ law that every engineer knows. Independent observations multiply,
so scores add, and therefore
\begin{equation}
\FI_{n}(\theta)=n\,\FI(\theta).
\label{eq:add}
\end{equation}
Ten measurements give ten times the information and only a $\sqrt{10}$
improvement in precision.

\subsection{First Reading: Estimation, and the Cram\'er--Rao Bound}

Let $\thh$ be any estimator of $\theta$. Because $\E[s]=0$, the
Cauchy--Schwarz inequality gives
\begin{equation}
\Cov(\thh,s)^{2}\le \Var(\thh)\,\Var(s)=\Var(\thh)\,\FI(\theta),
\label{eq:cs}
\end{equation}
and integration by parts gives $\Cov(\thh,s)=\E[\thh s]=\partial_{\theta}\E[\thh]$.
Therefore
\begin{equation}
\Var(\thh)\ \ge\ \frac{\big(\partial_{\theta}\E[\thh]\big)^{2}}{\FI(\theta)},
\label{eq:crlb}
\end{equation}
with the numerator equal to one for an unbiased estimator. Three lines, and
nothing in them refers to how $\thh$ is constructed. Weights, filters and
closed-form expressions are all functions of $X$, and all obey \eqref{eq:crlb}.
This is the formal reason a bound of classical estimation theory constrains a
neural network.

\subsection{Second Reading: Decision, and the Matched Filter}

Now let the parameter be the class. Take two classes with equal priors and
Gaussian class-conditional densities of equal covariance $\Sigma$ and means
$\boldsymbol{\mu}_{0},\boldsymbol{\mu}_{1}$. The log-likelihood ratio is
linear,
\begin{equation}
\ln\Lambda(x)=\boldsymbol{w}^{\top}x+\text{const},
\qquad
\boldsymbol{w}^{*}=\Sigma^{-1}\big(\boldsymbol{\mu}_{1}-\boldsymbol{\mu}_{0}\big),
\label{eq:wstar}
\end{equation}
and the optimal test thresholds the projection
$t=\boldsymbol{w}^{*\top}x$. Under either hypothesis $t$ is Gaussian, with
means separated by
\begin{equation}
d'^{2}=\big(\boldsymbol{\mu}_{1}-\boldsymbol{\mu}_{0}\big)^{\top}
\Sigma^{-1}\big(\boldsymbol{\mu}_{1}-\boldsymbol{\mu}_{0}\big)
\label{eq:dprime}
\end{equation}
and equal variance $d'^{2}$, so the optimal error is
\begin{equation}
P_{e}=Q(d'/2).
\label{eq:pe}
\end{equation}
Two special cases are worth separating, because they are the two names the
engineer already knows. If $\Sigma\propto I$ the template reduces to the
class-mean difference and \eqref{eq:wstar} is the \emph{matched filter}. If
$\Sigma$ is not proportional to the identity, the same template must first be
whitened, and \eqref{eq:wstar} is Fisher's linear discriminant
\cite{fisher1936}.

The two readings are one quantity. Consider the location family
$x\sim\mathcal{N}(\boldsymbol{\mu}_{0}+\alpha\Delta,\Sigma)$ with
$\Delta=\boldsymbol{\mu}_{1}-\boldsymbol{\mu}_{0}$. Its Fisher information
about $\alpha$ is $\Delta^{\top}\Sigma^{-1}\Delta$, which is exactly
\eqref{eq:dprime}. \emph{The separation that governs the error of the optimal
test is the Fisher information of the family that interpolates between the two
hypotheses.} Detection is estimation with a discrete parameter, and the ruler
does not change.

\subsection{The Ruler Is Exact When the Model Is Right}

Figure~\ref{fig:toyruler}(a) checks \eqref{eq:pe} directly: two unit-variance
Gaussians separated by $\Delta$, thresholded at the midpoint. Over
$d'\in[0.25,4]$ the predicted and the measured error agree to within
$1.6\times10^{-3}$, which is the sampling noise of $2\times10^{5}$ samples per
class. For Gaussian class-conditionals the predicted error is the error, to
within sampling noise.

\subsection{The Ruler Needs a Density}

Evaluating \eqref{eq:fi} requires the density. When only samples are available,
a tractable surrogate is the \emph{linear} Fisher information
\cite{weimar2025}
\begin{equation}
\LFI(\theta)=\big(\partial_{\theta}\boldsymbol{\mu}\big)^{\!\top}
\Sigma^{+}\big(\partial_{\theta}\boldsymbol{\mu}\big)\ \le\ \FI(\theta),
\label{eq:lfi}
\end{equation}
the information available to the best linear unbiased estimator
\cite{kay1993}. The inequality can be arbitrarily loose: for a zero-mean
Gaussian, estimating the scale gives $\partial_{\sigma}\E[X]=0$ and therefore
$\LFI=0$, while the true information is $2d/\sigma^{2}$. Linear read-outs are
optimal for a location parameter and blind to a scale parameter. This gap is
where learning enters: the \emph{linear} part of the information is what a
linear read-out can use, and a nonlinear map can make more of the total
information linearly accessible. Section~\ref{sec:inside} turns that
observation into an instrument.

\subsection{Information Cannot Increase Along a Chain}

For a Markov chain $\theta\to X\to Y\to Z$, the deep-layer score is the
conditional expectation of the shallow-layer score,
$\partial_{\theta}\ln p(z;\theta)=\E[s_{Y}|z]$, an $L^{2}$ projection. Jensen's
inequality then gives
\begin{equation}
\FI(\theta;Z)\ \le\ \FI(\theta;Y)\ \le\ \FI(\theta;X).
\label{eq:dpi}
\end{equation}
A deterministic processing chain can only lose information about a continuous
parameter. This is the constraint that makes the comparison meaningful, and it
is easily misread: it is compatible with a network beating a template, because
it forbids only manufacturing information that the sensor did not deliver.
What a network can do is decide \emph{which} function of the data to compute;
a classifier that thresholds a different statistic is using a different
function, still subject to \eqref{eq:dpi}.

\begin{figure*}[!t]
\centering
\includegraphics[width=\textwidth]{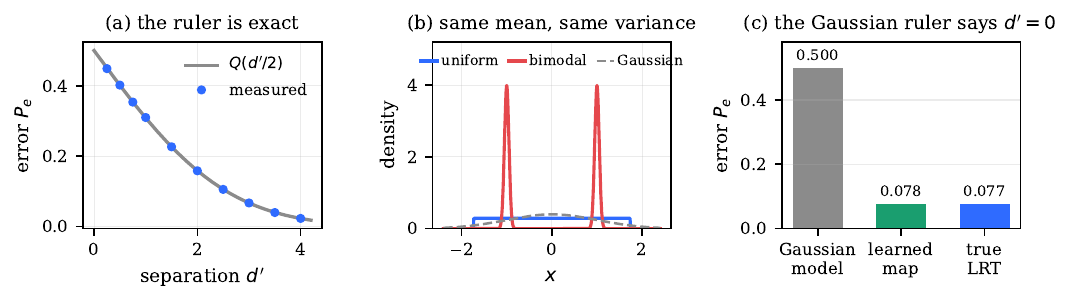}
\caption{The ruler in one dimension. (a) Two unit-variance Gaussians separated
by $\Delta$: the measured error follows $Q(d'/2)$ to within
$1.6\times10^{-3}$. (b) Two classes with \emph{identical} mean and
\emph{identical} variance but different shapes; the Gaussian fit (dashed) is the
same for both. (c) Consequently every Gaussian classifier reports essentially no
separation ($d'=0.003$) and delivers about $50\%$ error, while the true
likelihood-ratio test delivers $7.7\%$ and a learned map $7.8\%$.}
\label{fig:toyruler}
\end{figure*}

\section{Road One: The Assumed Manifold}
\label{sec:road1}
The first road assumes a probability model for the data and derives the optimal
rule from it. Gaussian class-conditionals make every step closed-form, and they
expose both what the assumption permits and where its ceiling comes from.

\subsection{The Bayes Rule, Derived}

Let $X\in\mathbb{R}^{d}$ have class-conditional density $p(x|y)$ and prior
$\pi_{k}$. A decision rule $\hat{y}=\tau(X)$ partitions the space into decision
regions $\mathcal{R}_{k}$, and its error is
\begin{equation}
P_{e}=\sum_{k}\pi_{k}\!\int_{\mathcal{R}_{k}^{c}} p(x|k)\,dx
=\int\Big[1-\max_{k}\ \pi_{k}p(x|k)\Big]dx .
\label{eq:pe2}
\end{equation}
Because the integrand can be minimised pointwise, the optimal rule assigns $x$
to the class maximising $\pi_{k}p(x|k)$:
\begin{equation}
\hat{y}_{\rm MAP}(x)=\argmax_{k}\ \pi_{k}\,p(x|k).
\label{eq:map}
\end{equation}
No assumption on the form of $\tau$ entered, so \eqref{eq:map} is optimal among
\emph{all} decision rules, and its error is the Bayes risk---the floor of the
problem. For two classes, \eqref{eq:map} becomes a threshold on the likelihood
ratio,
\begin{equation}
\hat{y}=1\iff
\Lambda(x)=\frac{p(x|1)}{p(x|0)}>\frac{\pi_{0}}{\pi_{1}},
\label{eq:lrt}
\end{equation}
which is the Bayesian form of the Neyman--Pearson lemma \cite{neyman1933}: among
all tests with a given false-alarm probability, thresholding $\Lambda$
maximises detection. Equation~\eqref{eq:lrt} says that the entire difficulty of
recognition is concentrated in one place---obtaining $\Lambda$, equivalently
obtaining the densities.

\subsection{The Whole Classifier Is Ten Images and One Matrix}

\begin{figure}[!t]
\centering
\includegraphics[width=\columnwidth]{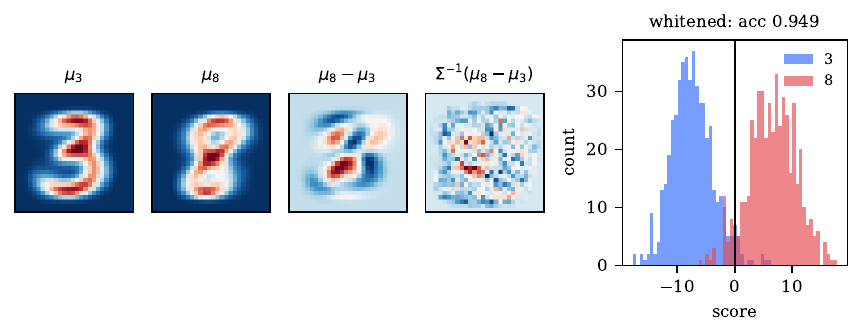}
\caption{The Gaussian detector seen as an image (digits $3$ and $8$, MNIST,
shared covariance). From left: the class means $\boldsymbol{\mu}_{3}$ and
$\boldsymbol{\mu}_{8}$; the matched-filter template
$\boldsymbol{\mu}_{8}-\boldsymbol{\mu}_{3}$; and the whitened template
$\Sigma^{-1}(\boldsymbol{\mu}_{8}-\boldsymbol{\mu}_{3})$, which is Fisher's
linear discriminant. Right: the whitened score on the held-out test set with
the equal-prior threshold.}
\label{fig:detector}
\end{figure}

For Gaussian classes with equal covariance, $\ln\Lambda$ is linear, so the
optimal detector is the template \eqref{eq:wstar}: correlate the image with a
single fixed image and threshold. Figure~\ref{fig:detector} shows both versions
of that template for the digits $3$ and $8$. The mean images are immediately
recognisable; their difference highlights exactly the strokes where an $8$
differs from a $3$; the whitened template is visibly noisier, because
$\Sigma^{-1}$ amplifies directions in which the class-conditional variance
happens to be small. On the held-out test set the plain matched filter reaches
$86.9\%$ and its whitened version $94.9\%$---the whole content of ``estimate
the mean and the covariance'' is contained in these two images.

\begin{figure*}[!t]
\centering
\includegraphics[width=\textwidth]{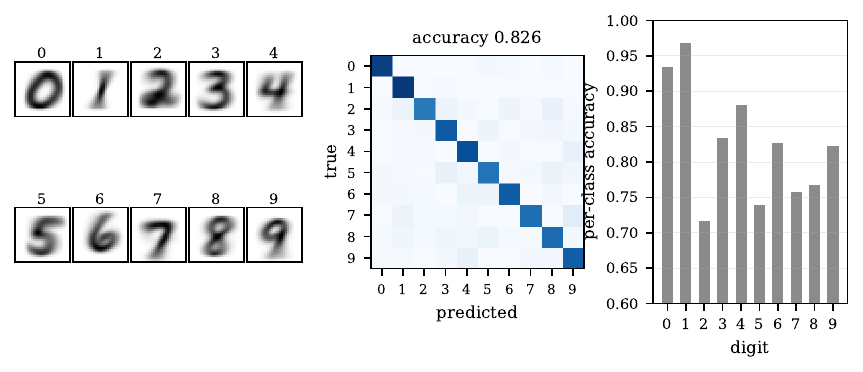}
\caption{Ten-class recognition on the assumed manifold. Left: the entire model
is ten estimated class means plus one pooled covariance; the decision rule is
the filter bank \eqref{eq:bank}. Middle: confusion matrix on $5\,000$ held-out
images, accuracy $82.6\%$. Right: per-class accuracy; the errors concentrate on
digit pairs with coincident strokes.}
\label{fig:tenclass}
\end{figure*}

The same structure scales to ten classes: the classifier is a bank of ten
linear filters,
\begin{equation}
\hat{y}(x)=\argmax_{k}\ \big[\boldsymbol{w}_{k}^{\top}x+b_{k}\big],
\qquad
\boldsymbol{w}_{k}=\Sigma^{-1}\boldsymbol{\mu}_{k},
\label{eq:bank}
\end{equation}
so the complete recognition system is ten estimated mean images and one pooled
covariance; no optimisation or network is involved. Figure~\ref{fig:tenclass}
shows the ten templates and what the system delivers: $82.6\%$ accuracy, with
errors concentrated where strokes coincide, and the per-class accuracy falling
to $71.7\%$ for the digit $2$.

\subsection{Fitting Is a Projection}
\label{sec:geom}

\begin{figure*}[!t]
\centering
\includegraphics[width=\textwidth]{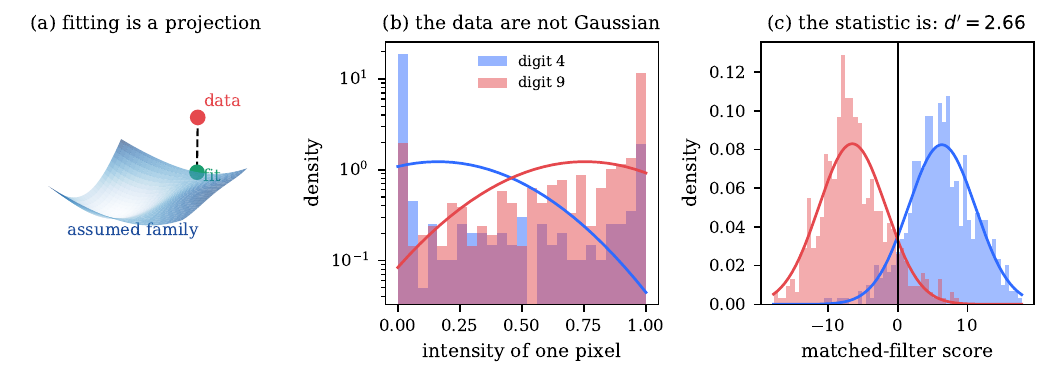}
\caption{Model mismatch, geometrically and numerically. (a) A parametric family
is a surface in the space of distributions; fitting is a projection onto it.
(b) The data are far from that surface: the intensity of a single MNIST pixel
for the digits $4$ and $9$, with the Gaussian densities the model assumes.
(c) The statistic survives the projection: the matched-filter score for the
same pair is close to Gaussian, and the ruler's reading of it is accurate.}
\label{fig:geometry}
\end{figure*}

A parametric family is a surface in the space of distributions, and fitting it
is a projection onto that surface (Fig.~\ref{fig:geometry}(a)). What the
projection keeps is the part of the data that the family can express; what it
discards is the model mismatch. This is not a metaphor: the mismatch has a
number, the Kullback--Leibler divergence between the data and the fitted
density.

On MNIST the mismatch is visible at the level of a single pixel
(Fig.~\ref{fig:geometry}(b)). The intensity of one pixel is not Gaussian at
all---it is a spike at zero plus a long tail---and the Gaussian model fits it
badly. What survives the projection is the \emph{statistic}, not the density:
the matched-filter score is a weighted sum over $784$ pixels, and sums of many
terms are close to Gaussian (Fig.~\ref{fig:geometry}(c)), with a divergence to
the fitted Gaussian of only $0.12$ and $0.15$\,nats for the two classes. This
is why the ruler remains useful on real data even though the Gaussian density it
was derived from does not describe the data: the quantity that enters the error
formula is a one-dimensional statistic, and that statistic is nearly Gaussian.

It also explains the residual error of the road. For the pair $4$ versus $9$ the
model reports a separation of $d'=2.66$ on its own statistic, the ruler
predicts $9.2\%$ error, and the classifier delivers $8.7\%$. The reading is
accurate; the separation is simply small, and its size is set by the projection.

\subsection{The Ceiling, and Where It Comes From}

The ceiling has two faces, one statistical and one combinatorial.

\begin{figure*}[!t]
\centering
\includegraphics[width=\textwidth]{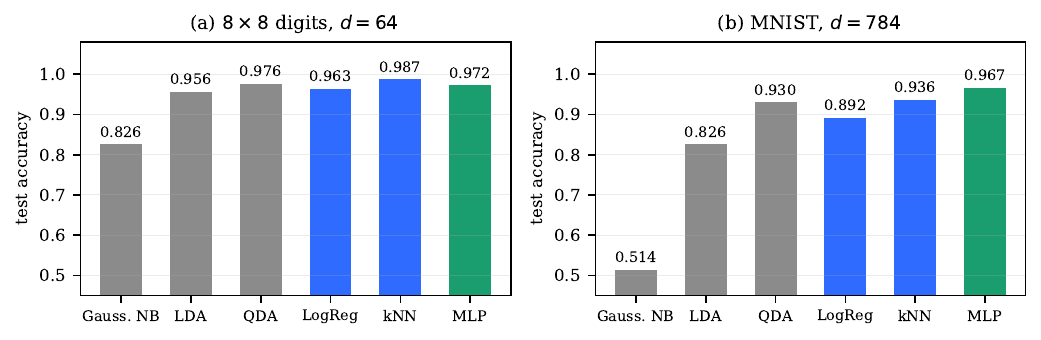}
\caption{The same six methods, two dimensions. Grey: the Gaussian family;
green: the learned network; blue: other discriminative methods. (a) On
$8\times8$ digits the Gaussian model with the right covariance assumption is
within $1.1$ points of the best method. (b) On MNIST the Gaussian models fall
behind. The ordering changes with the ratio of parameters to data.}
\label{fig:mnist}
\end{figure*}

The statistical face is estimation. A per-class covariance in $d$ dimensions
has $d(d+1)/2$ parameters; at $d=784$ that is $3.1\times10^{5}$ per class, to be
estimated from $2\times10^{3}$ images per class. The more expressive Gaussian
model is therefore not automatically the better one: it must be regularised
before it works at all. Table~\ref{tab:digits} and Fig.~\ref{fig:mnist} compare
the Gaussian models with the standard discriminative baselines
\cite{duda2001,hastie2009}. On $8\times8$
digits ($d=64$) the regularised quadratic model is the strongest Gaussian model
and is within $1.1$ points of the best method in the table. At $d=784$ the same
model falls nearly four points behind a plain multilayer perceptron.

The combinatorial face is worse. Discretise each of $64$ pixels into four levels
and estimate the density non-parametrically: there are $4^{64}\approx
3.4\times10^{38}$ cells, and $1\,797$ images populate a fraction of them of
order $10^{-35}$. Non-parametric density estimation is not difficult here; it is
impossible, because the number of cells exceeds the number of images by about
$35$ orders of magnitude. Assuming the shape of the density is the only escape,
and the assumption is what sets the ceiling.

\begin{table}[!t]
\centering
\caption{Test accuracy of generative and discriminative recognisers on two
handwritten-digit datasets that differ only in dimension. All numbers measured
on the same splits by the code accompanying this paper.}
\label{tab:digits}
\begin{tabular}{@{}lcc@{}}
\toprule
Method & $8\times8$ ($d{=}64$) & MNIST ($d{=}784$)\\
\midrule
Gaussian, diagonal covariance & $0.826$ & $0.514$\\
Gaussian, shared covariance (LDA) & $0.956$ & $0.826$\\
Gaussian, per-class covariance (QDA) & $0.976$ & $0.930$\\
Logistic regression & $0.963$ & $0.892$\\
$k$-nearest neighbours & $\mathbf{0.987}$ & $0.936$\\
Multilayer perceptron & $0.972$ & $0.967$\\
Convolutional network & -- & $\mathbf{0.980}$\\
\bottomrule
\end{tabular}
\end{table}

\subsection{When the Assumption Is Exactly Wrong}
\label{sec:toy}

The cleanest illustration of the assumption failing needs no images at all. Take two
one-dimensional classes with \emph{identical} mean and \emph{identical}
variance: class $0$ uniform on $[-\sqrt{3},\sqrt{3}]$, class $1$ a symmetric
mixture of two narrow Gaussians at $\pm0.999$ (Fig.~\ref{fig:toyruler}(b)). The
Gaussian model cannot see them apart, because the sufficient statistics of the
Gaussian model---the mean and the variance---are the same for both classes. It
reports $d'=0.003$ and predicts $49.9\%$ error; it delivers $49.96\%$. The true
likelihood-ratio test, which is not constrained to a Gaussian family, delivers
$7.7\%$.

Nothing about the data changed. What changed is the family the classifier was
allowed to use. The ruler reported, correctly, that the information the
Gaussian model can reach is essentially zero. This is the sense in which an
assumed manifold locks the ceiling: the model can be right about the moments and
still unable to represent what distinguishes the classes.

\section{Road Two: The Learned Manifold}
\label{sec:learned}
The lesson of Section~\ref{sec:road1} is that the posterior $p(y|x)$ is what a
classifier needs, while the class-conditional density $p(x|y)$ is the object
that is hard to obtain. Discriminative learning parameterises $p(y|x)$ directly
and never forms the density.

\subsection{Cross-Entropy Recovers the Posterior}

Let $q(y|x)$ be any scorer and $L=-\E[\ln q(y|X)]$ the cross-entropy, which is
the negative log-likelihood of the labels under $q$. Gibbs'
inequality gives
\begin{equation}
L\ \ge\ \E\big[-\ln p(y|X)\big],
\label{eq:ce}
\end{equation}
with equality if and only if $q^{*}(y|X)=p(y|X)$.
The minimiser of cross-entropy is therefore the posterior itself
\cite{bishop2006}. A network trained to convergence with a softmax output and
cross-entropy has the Bayes posterior as its unique global optimum; for two
classes, its decision boundary at $q=1/2$ is the likelihood-ratio contour of
\eqref{eq:lrt}. A trained classifier \emph{is} a statistical test.

The smallest instantiation makes the statement checkable. For two Gaussian
classes with equal covariance the posterior is exactly a sigmoid of a linear
function, so the optimal detector is a single neuron with weights
$\boldsymbol{w}^{*}=\Sigma^{-1}(\boldsymbol{\mu}_{1}-\boldsymbol{\mu}_{0})$
and bias
$b^{*}=-\tfrac12(\boldsymbol{\mu}_{1}^{\top}\Sigma^{-1}\boldsymbol{\mu}_{1}
-\boldsymbol{\mu}_{0}^{\top}\Sigma^{-1}\boldsymbol{\mu}_{0})$.
Taking $\Sigma=I$ for the experiment, training one neuron with cross-entropy on
$1.5\times10^{5}$ samples from
$\mathcal{N}(\boldsymbol{\mu}_{0},I)$ and $\mathcal{N}(\boldsymbol{\mu}_{1},I)$
returns $\boldsymbol{w}=(1.988,-0.999)$ against the optimum $(2,-1)$, a
direction cosine of $0.999998$, a norm ratio of $0.995$, and a test accuracy of
$86.79\%$ against the Bayes optimum $86.82\%$. The classical perceptron, given a
sigmoid and a cross-entropy loss, is the matched filter.

\subsection{What the Network Does: It Changes the Space}

\begin{figure*}[!t]
\centering
\includegraphics[width=\textwidth]{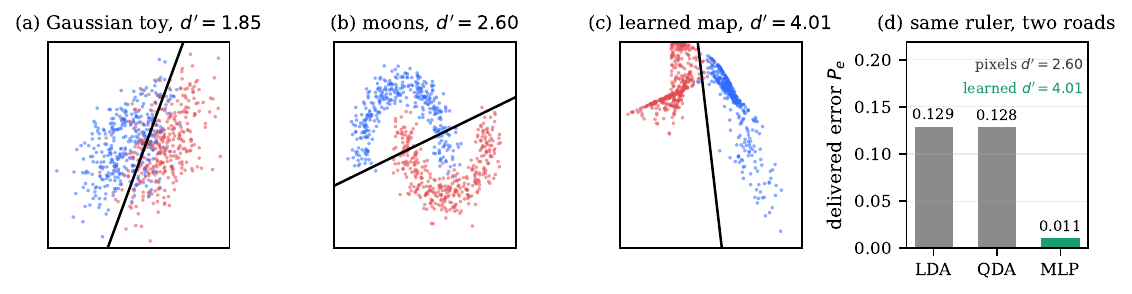}
\caption{The ruler on the two toy problems. (a) When the Gaussian assumption
holds, the linear boundary is optimal; a learned representation does not improve
on it. (b) On two entangled classes the linear boundary is wrong. (c) The
learned representation separates the classes with a linear boundary.
(d) Errors delivered by the three classifiers on the entangled toy, with the
separation each one achieves on the ruler.}
\label{fig:toymanifold}
\end{figure*}

The neuron above recovered the optimum \emph{within} a space. We first ask
whether learning has anything to add when the optimum is already in the space.
Take two Gaussian classes in two dimensions with means $(\pm0.8,0)$ and a shared
covariance of unit variances and correlation $0.5$; the optimal boundary is a
line. In the input space the ruler reads $d'=1.85$, and a network trained on the
same data maps the points into a two-dimensional representation in which it
reads $d'=1.91$. The linear Gaussian classifier delivers $17.8\%$ and the
network $17.9\%$ (Fig.~\ref{fig:toymanifold}(a)). When the assumption holds,
learning has little to add.

The interesting case is when the optimum is not in the space at all.
Figure~\ref{fig:toymanifold}(b)--(d) shows the two entangled classes of the
standard two-moons problem. In the input space the ruler reads $d'=2.60$ and
predicts $9.7\%$ error; the linear Gaussian classifier delivers $12.9\%$ and the
quadratic one $12.8\%$, because a straight line and a conic cannot follow the
two arcs. A small network maps the same points into a two-dimensional
representation in which the ruler reads $d'=4.01$ and a linear read-out delivers
$1.2\%$; the network's own read-out delivers $1.1\%$. The representation was
chosen so that the linear part of the information---the part a classifier
actually uses---is larger.

What the network learned is the space in which the matched filter is applied.
The softmax is a linear functional on the representation, that is, an inner
product with a learned template in a high-dimensional feature space. In these
terms, a network is a map into a space in which the classes are separated by
hyperplanes, and the classifier thresholds an inner product. Road two contains
road one as the special case in which the map is the identity. When the
assumption fails, the representation is where the gain comes from.

\subsection{Convolution Is a Statement About Parameter Count}

\begin{figure}[!b]
\centering
\includegraphics[width=\columnwidth]{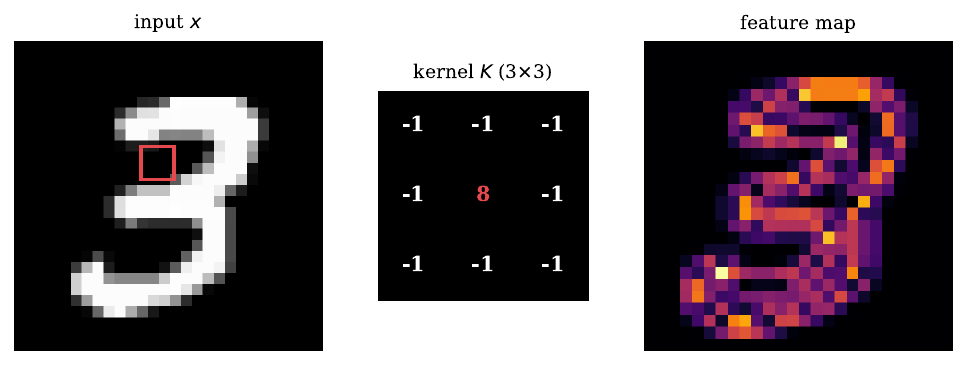}
\caption{Convolution as parameter sharing. One $3\times3$ edge-detecting kernel
is applied at every position of a $28\times28$ digit; the response is the
feature map on the right. Nine weights replace the $6.1\times10^{5}$ of a dense
layer, and the same detector is reused across the image.}
\label{fig:conv}
\end{figure}

Why is the learned representation so cheap to find on images? Because a
convolutional layer asserts something about the data. A dense layer mapping
$784$ pixels to $784$ units needs $6.1\times10^{5}$ weights; a $3\times3$ kernel
needs nine, applied at every position (Fig.~\ref{fig:conv}). Convolution is
therefore not a mysterious operation but a parameter-sharing constraint: it
asserts that the same local detector is relevant everywhere. Two consequences
follow, both consequences of the constraint rather than of the arithmetic:
translation equivariance, and a parameter count that grows with the kernel
rather than with the image. Stacking such layers composes local detectors into
larger structures, which is the inductive bias that makes deep networks
sample-efficient on images \cite{lecun1998,krizhevsky2012}. The network used
below has $46\,730$ parameters---about seven times fewer than the $3.2\times
10^{5}$ numbers that make up the Gaussian model it is compared with (ten mean
images and one pooled covariance), and sixty times fewer than a per-class
covariance would require.

\subsection{The Same Ruler on Real Digits}
\label{sec:audit2}

We now repeat the toy measurement on MNIST, in a form that is symmetric between
the two roads. For each of the $45$ class
pairs we take \emph{the statistic the classifier actually thresholds}---the
matched-filter score for road one, the difference of the two logits for road
two---and measure, on held-out data, the separation $d'$ of that statistic, the
error the ruler predicts, and the error the classifier delivers.

\begin{figure*}[!t]
\centering
\includegraphics[width=\textwidth]{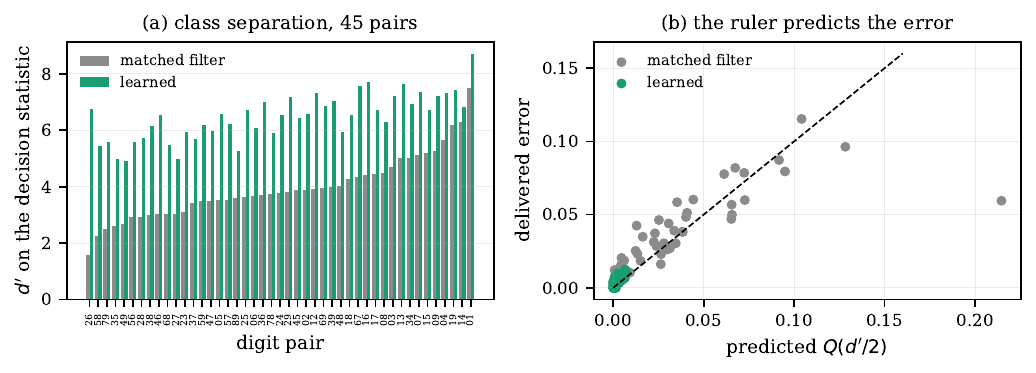}
\caption{The ruler on both roads, MNIST, $45$ class pairs. (a) Separation $d'$
of the statistic each classifier thresholds, measured on held-out data; pairs
ordered by the matched filter's separation. (b) The error the ruler predicts
against the error the classifier delivers. Both roads sit close to the diagonal,
which is the point: one formula describes a template and a network alike.}
\label{fig:dprime}
\end{figure*}

The result is Fig.~\ref{fig:dprime}. The ruler predicts the delivered error on
both roads: the mean predicted and delivered pairwise errors are $3.97\%$ and
$4.05\%$ for the matched filter, and $0.13\%$ and $0.28\%$ for the network.
Predicted and delivered errors correlate across the $45$ pairs with Pearson
coefficients of $0.76$ and $0.77$. What differs between the roads is the
separation: the matched filter separates the pairs by $d'=3.95$ on average
(minimum $1.58$), the network by $d'=6.48$ (minimum $4.91$). The largest
delivered pairwise error is $11.5\%$ for the matched filter (digits $7$ and
$9$) and $1.3\%$ for the network (digits $3$ and $5$).

\begin{figure*}[!t]
\centering
\includegraphics[width=\textwidth]{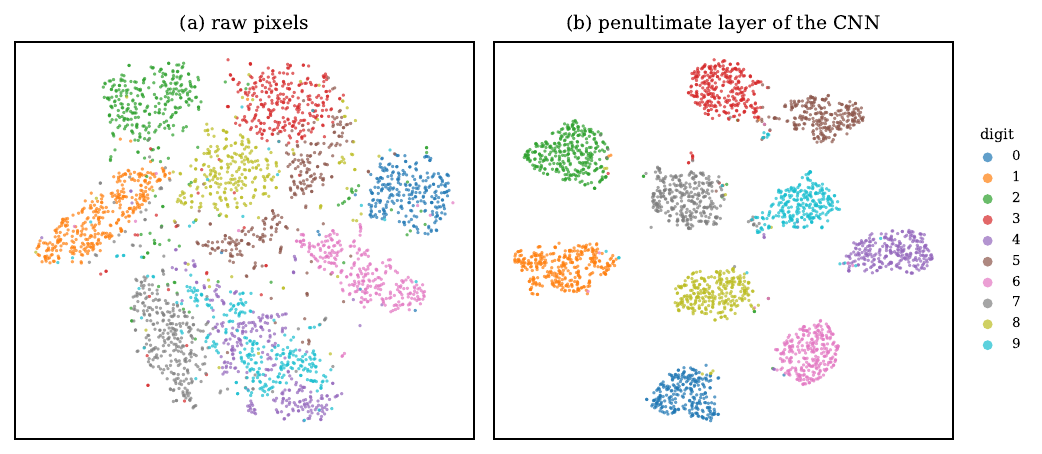}
\caption{The same $3\,000$ test images, drawn twice. (a) t-SNE of the raw
pixels: the classes overlap. (b) t-SNE of the penultimate layer of the
convolutional network: the classes are pulled apart. Nothing was added to the
data; the representation was chosen so that the linear read-out reaches more of
the information.}
\label{fig:tsne}
\end{figure*}

The effect is also visible in the representation itself.
Figure~\ref{fig:tsne} shows the same $3\,000$ test images in the raw pixels and
in the penultimate layer of the network: the classes overlap in the first and
separate in the second.

Two details deserve a closer look, because they test how far the Gaussian
reading can be pushed on the two roads.

First, the Gaussian model's \emph{own} parameters over-report. Fitted on
$20\,000$ images, the model claims a mean separation of $d'=6.01$ from its
estimated means and covariance; measured on held-out data, the statistic it
produces separates the classes by $d'=3.95$. Estimating a $784\times784$
covariance from finite data is optimistic about its own precision, and the
ruler, applied honestly, corrects for it.

Second, the network's statistic is not Gaussian either, and the ruler is
correspondingly optimistic: it predicts $0.13\%$ where the network delivers
$0.28\%$. Pair by pair the effect is sharper---the ratio of delivered to
predicted error lies within a factor of two for $34$ of the $45$ pairs on the
matched filter and for $9$ of the $31$ pairs on which the network's delivered
error is non-zero, consistent with a statistic further from Gaussian. The
correction is a factor of two on average, not an order of magnitude.

\section{Reading the Ruler Inside a Network}
\label{sec:inside}
Sections~\ref{sec:road1} and~\ref{sec:learned} applied the ruler at the output
of a classifier. To read it inside a network---to ask how much of the
information survives each layer---one must evaluate \eqref{eq:fi} on the output
distribution of a hidden layer, which is high-dimensional and unknown. This
section describes how that is done, and what it reveals. It follows the
construction of Weimar \emph{et al.}\ \cite{weimar2025}, whose Gaussian
experiment we reproduce independently.

\subsection{The Surrogate, Its Bias, and How to Lift It}

Replacing $\boldsymbol{\mu}$ and $\Sigma$ in \eqref{eq:lfi} by sample moments
gives an estimator that is biased upwards by finite-sample and
finite-difference effects. The approximately unbiased form is
\begin{equation}
\hat{\LFI}(\theta)=\big(\partial_{\theta}\hat{\boldsymbol{\mu}}\big)^{\!\top}
\hat{\Sigma}^{+}\big(\partial_{\theta}\hat{\boldsymbol{\mu}}\big)
-\frac{2d'}{N_{\rm s}\,(2\Delta\theta)^{2}},
\label{eq:lfibias}
\end{equation}
with $\hat{\Sigma}^{+}$ a truncated pseudo-inverse and $\Delta\theta$ the
half-step of the symmetric finite difference.

Because $\LFI\le\FI$, the surrogate under-reports, and the repair exploits a
simple fact: \emph{redundancy helps linear estimators}. Duplicating the same
information on several channels cannot create information, but it makes more of
it reachable by a linear read-out. The lifting procedure of \cite{weimar2025}
draws a random matrix
$A\in\mathbb{R}^{d'\times d}$, forms $Y=\varphi(AX)+\varepsilon$ with the leaky
rectifier $\varphi$ of their Appendix~E (slope $0.7$) and a small noise,
estimates \eqref{eq:lfibias} on $Y$, and
increases $d'$ until the estimate stops growing.

\begin{figure}[!t]
\centering
\includegraphics[width=0.86\columnwidth]{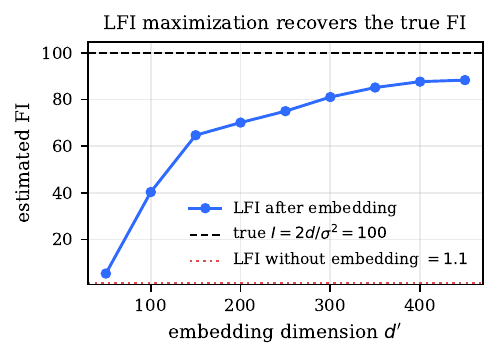}
\caption{Lifting the surrogate. Estimating the standard deviation of a
zero-mean Gaussian, the plain linear Fisher information is almost zero because
the mean does not depend on the scale; successive random embeddings lift the
estimate towards the analytic value, reproducing Fig.~3 of \cite{weimar2025}.}
\label{fig:lfi}
\end{figure}

The instrument was validated in two ways. Our implementation of
the deterministic core agrees with the authors' released routine
\cite{weimar2025code} to machine
precision on random problems of dimension $16$, $64$ and $150$ (relative
differences $1.1\times10^{-16}$, $1.6\times10^{-16}$, $2.0\times10^{-16}$). And
on the worst case identified in Section~\ref{sec:ruler}---estimating the scale of
a zero-mean Gaussian, where the plain surrogate is essentially blind---successive
embeddings lift the estimate from $1.12$ to $86.7$ against an analytic value of
$100$ (Fig.~\ref{fig:lfi}). On the input layer of the experiment below, where
the true information is known to be $256$, the estimator returns $253.59$.

\subsection{Information Flow Through a Trained Network}

\begin{figure*}[!t]
\centering
\includegraphics[width=\textwidth]{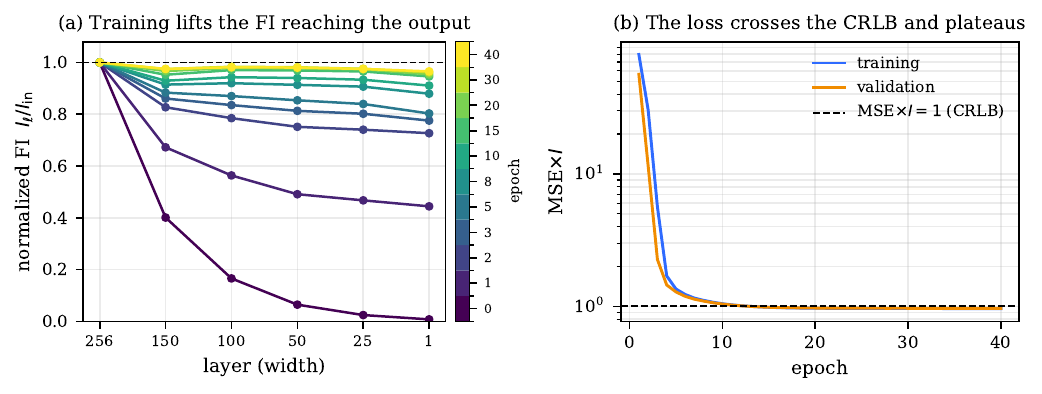}
\caption{Reproduction of the Gaussian experiment of \cite{weimar2025}.
(a) Normalised Fisher information versus depth, for increasing
training. A randomly initialised network leaks information at every layer;
training turns the chain into a nearly lossless channel. (b) Normalised loss
$\mathrm{MSE}\times\FI$; the dashed line is the Cram\'er--Rao bound, and the
crossing marks where the loss settles onto its plateau.}
\label{fig:flow}
\end{figure*}

The experiment is the parameter-estimation task of \cite{weimar2025}, with a
known answer. Data are
$256$-dimensional with $\Sigma=I$ and mean $\boldsymbol{\mu}(\theta)=\theta
\mathbf{1}$, so the analytic input information is $\FI_{\rm in}=d/\sigma^{2}=256$;
a network $256$--$150$--$100$--$50$--$25$--$1$ is trained to output $\theta$
from a single noisy image. The information is then measured at every layer, at
several stages of training (Table~\ref{tab:flow}, Fig.~\ref{fig:flow}(a)).

At initialisation the information collapses with depth: $0.401$, $0.166$,
$0.064$, $0.024$ and $0.008$ at the output. Five compressions, each a random
linear map followed by a rectifier, leave $0.8\%$ of the input information.
Training restores it, and the profile changes shape as well as level: by epoch
$40$ every hidden layer retains at least $97.5\%$, and the output retains
$96.6\%$. The network has
learned to be an almost lossless channel for exactly the quantity it was asked
to estimate.

The same measurement supplies the stopping criterion of \cite{weimar2025}, which
needs no validation set. Since \eqref{eq:crlb} sets the achievable error at
$1/\FI$, the product
$\mathrm{MSE}\times\FI$ cannot fall below one for an unbiased estimator, and the
epoch at which it crosses one is the epoch at which the network has reached the
precision the data allow. In our run the product falls from $79.8$ at epoch $1$
to $1.05$ at epoch $10$, crosses one at epoch $13$ and plateaus at $0.961$
(Fig.~\ref{fig:flow}(b)); the training and validation curves agree to within
$5\%$ from epoch $5$ onward. The terminal value below
one is not a violation of the bound: \eqref{eq:crlb} constrains unbiased
estimators, and the weight decay induces a shrinkage bias.

\begin{table}[!t]
\centering
\caption{Normalised Fisher information $\FI_\ell/\FI_{\rm in}$ per layer (widths
$256,150,100,50,25,1$) at several epochs; reproduction of the Gaussian
experiment of \cite{weimar2025}.}
\label{tab:flow}
\setlength{\tabcolsep}{3.6pt}
\begin{tabular}{@{}lcccccc@{}}
\toprule
Epoch & $L_0$ & $L_1$ & $L_2$ & $L_3$ & $L_4$ & $L_5$\\
\midrule
0  & 1.000 & 0.401 & 0.166 & 0.064 & 0.024 & \textbf{0.008}\\
1  & 1.000 & 0.672 & 0.564 & 0.491 & 0.467 & 0.444\\
5  & 1.000 & 0.883 & 0.870 & 0.854 & 0.840 & 0.803\\
10 & 1.000 & 0.929 & 0.943 & 0.940 & 0.933 & 0.911\\
20 & 1.000 & 0.967 & 0.979 & 0.977 & 0.974 & 0.954\\
40 & 1.000 & 0.975 & 0.982 & 0.980 & 0.975 & \textbf{0.966}\\
\bottomrule
\end{tabular}
\end{table}

\subsection{What the Trained Estimator Turned Out to Be}

The same measurements show what the trained network has become. Three classical
statements can be checked on it quantitatively.

\emph{It is the conditional mean.} Minimising $\E[(\theta-\tau(X))^{2}]$
pointwise in $a=\tau(X)$ gives
\begin{equation}
\tau^{*}(X)=\E[\theta|X],
\label{eq:condmean}
\end{equation}
with no assumption on the architecture. A network trained with squared error
therefore targets the Bayes-optimal estimator \cite{cover2006}.

\begin{figure*}[!t]
\centering
\includegraphics[width=\textwidth]{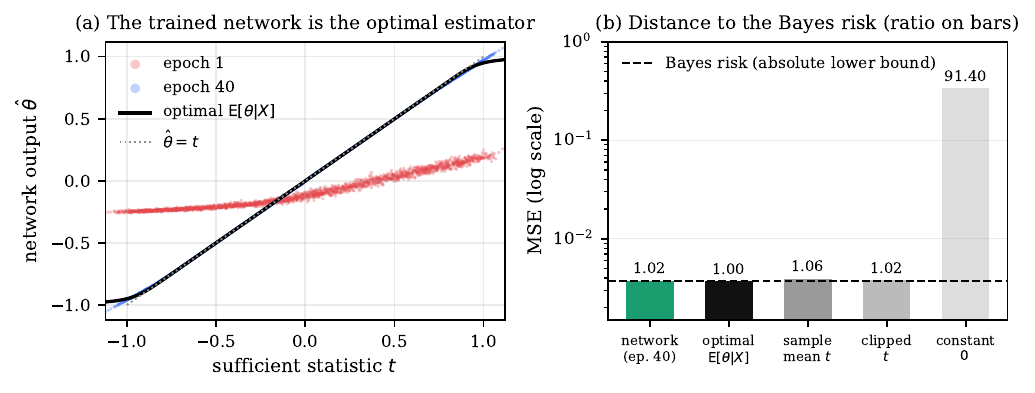}
\caption{(a) Network output against the sufficient statistic $t$, compared with
the Bayes-optimal estimator $\E[\theta|X]$ of \eqref{eq:condmean}. At epoch $40$
the network lies on the theoretical curve; at epoch $1$ it is nearly flat.
(b) Mean-squared
error of several estimators normalised by the Bayes risk: the trained network is
within $1.9\%$ of the absolute lower bound.}
\label{fig:sufficient}
\end{figure*}

\emph{It is a function of a sufficient statistic.} For
$X=(x_{1},\dots,x_{d})$ with $x_{i}\sim\mathcal{N}(\theta,\sigma^{2})$,
\begin{equation}
p(\theta|X)\propto p(\theta)\exp\!\left\{\frac{d\theta}{\sigma^{2}}t
-\frac{d}{2\sigma^{2}}\theta^{2}\right\},
\qquad t=\frac{1}{d}\sum_{i}x_{i},
\label{eq:sufficient}
\end{equation}
so the optimal estimator depends on the $256$-dimensional data only through the
scalar $t$, the sufficient statistic that Appendix~A of \cite{weimar2025} links
to the conservation of Fisher information. This is a falsifiable prediction, and
the network satisfies it (Fig.~\ref{fig:sufficient}(a)): adding a perturbation
with exactly zero mean leaves $t$ unchanged while altering every other
statistic, and the relative change of the network output is $2.95\%$ at epoch
$1$ but $0.07\%$ at epoch $40$. The network organised itself around the
sufficient statistic without being told to.

\begin{figure}[!t]
\centering
\includegraphics[width=0.9\columnwidth]{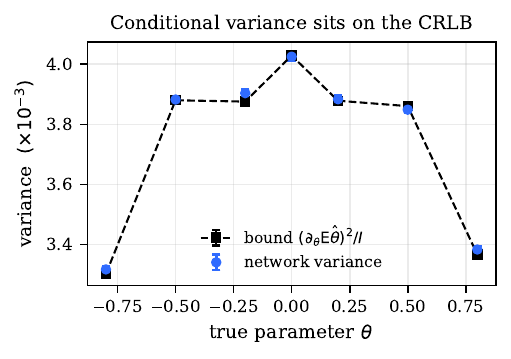}
\caption{Conditional variance of the trained network against the generalised
Cram\'er--Rao bound $\gamma^{2}/\FI$ as a function of the true parameter. The
two curves agree to within $0.8\%$; the decrease at the edges reflects the
shrinkage induced by the support of the prior.}
\label{fig:crlb}
\end{figure}

\emph{It approaches the bounds.} For any estimator,
\begin{equation}
\begin{aligned}
\E[(\thh-\theta)^{2}]
&=\E\big[(\thh-\E[\theta|X])^{2}\big]+\E\big[\Var(\theta|X)\big]\\
&\ge\ \E\big[\Var(\theta|X)\big],
\end{aligned}
\label{eq:bayesrisk}
\end{equation}
the Bayes risk, which constrains biased estimators as well. Computed by
quadrature from the posterior, the Bayes risk is $3.683\times10^{-3}$; the
trained network achieves $3.754\times10^{-3}$, i.e.\ $1.9\%$ above the absolute
floor, and beats the sample mean ($3.886\times10^{-3}$); see
Fig.~\ref{fig:sufficient}(b). The pointwise statement is stronger still: writing
$\gamma(\theta)=\partial_{\theta}\E[\thh]$, the generalised bound
$\gamma^{2}/\FI$ \cite{kay1993,weimar2025} is matched by the measured
conditional variance of the network output to within $0.8\%$ at all seven
parameter values tested (Fig.~\ref{fig:crlb}). Within the resolution of the
experiment, the network is an efficient estimator.

\section{Synthesis: One Ruler, Two Roads}
\label{sec:synthesis}
The measurements of Sections~\ref{sec:road1}--\ref{sec:inside} are collected in
Table~\ref{tab:ruler}. The \emph{same} formula predicts the performance of a
fixed template and of a trained network, and the network wins for a reason the
formula itself names---it achieves a larger separation on the same ruler.

\begin{table*}[!t]
\centering
\caption{One ruler, two roads. Every entry is measured with the code
accompanying this paper; classification numbers are on held-out data. For the
classification rows, road one is the shared-covariance Gaussian model; the
per-class-covariance variant is reported in Table~\ref{tab:digits}. $d'$ is the
separation of the statistic the classifier thresholds, and where applicable the
last two columns give the error the ruler predicts from it.}
\label{tab:ruler}
\renewcommand{\arraystretch}{0.98}
\begin{tabular}{@{}llcccc@{}}
\toprule
 & Quantity & Road one & Road two & \multicolumn{2}{c}{Ruler $Q(d'/2)$}\\
\cmidrule(l){5-6}
 & & (assumed manifold) & (learned manifold) & road one & road two\\
\midrule
Toy, Gaussian & $d'$ & $1.85$ (input) & $1.91$ (representation) & \multicolumn{2}{c}{--}\\
 & error & $17.8\%$ & $17.9\%$ & $17.7\%$ & $17.0\%$\\
Toy, entangled & $d'$ & $2.60$ (input) & $4.01$ (representation) & \multicolumn{2}{c}{--}\\
 & error & $12.9\%$ & $1.1\%$ & $9.7\%$ & $2.2\%$\\
MNIST, $45$ pairs & mean $d'$ & $3.95$ & $6.48$ & \multicolumn{2}{c}{--}\\
 & mean pairwise error & $4.05\%$ & $0.28\%$ & $3.97\%$ & $0.13\%$\\
MNIST, $10$ classes & accuracy & $82.6\%$ & $98.0\%$ & \multicolumn{2}{c}{--}\\
Estimation network & $\FI_{\rm out}/\FI_{\rm in}$ & $0.008$ (untrained) & $0.966$ (trained)
 & \multicolumn{2}{c}{$\le 1$ by \eqref{eq:dpi}}\\
 & MSE / Bayes risk & -- & $1.019$ & \multicolumn{2}{c}{$1.000$ (floor)}\\
\bottomrule
\end{tabular}
\end{table*}

The evidence for the three claims of the introduction is now in place.

\emph{The ceiling of the classical road is set by the assumed manifold.} In the
one-dimensional toy the Gaussian model is effectively blind ($d'=0.003$, error
$49.96\%$) while the data allow $7.7\%$; on the entangled toy the linear
boundary delivers $12.9\%$ where a learned network delivers $1.1\%$; on MNIST
the shared-covariance Gaussian road stops at $82.6\%$, and giving each class its
own covariance raises it only to $93.0\%$. In every case the ruler is correct
about what the road can do.

\emph{Learning is the reshaping of the representation.} The network does not
violate \eqref{eq:dpi}: it changes which function of the data is computed. The
separation of the statistic it thresholds is larger by a factor of $1.6$ on
average on MNIST and $1.5$ on the entangled toy, and the error falls by the
amount $Q(d'/2)$ predicts, to within roughly a factor of two.

\emph{The two roads are two points on one scale.} A single neuron trained with
cross-entropy recovers the matched filter to a direction cosine of $0.999998$;
when the Gaussian assumption holds, both roads land on the same point of the
ruler; and when it does not, the learned road reshapes the representation until
the ruler reads higher. The classical road's ceiling is set by its assumed
manifold.

\subsection{Practical Consequences}

Three practical consequences follow.

First, the assumption is the design decision. If the class-conditional density
is known or well approximated by a Gaussian, the closed-form solution is
optimal and cheap, and learning has little to add. The mathematics of the
classical road does not fail; its manifold does not contain the data.

Second, the ruler can be used as a diagnostic. Comparing $Q(d'/2)$, computed on
the statistic a classifier thresholds, with the error that classifier delivers
separates two different problems: a large gap means the statistic is not
Gaussian, a small $d'$ means the representation is poor. Both are actionable,
and neither requires inspecting a weight.

Third, when the task is estimation rather than classification, the same ruler
gives the stopping criterion of \cite{weimar2025}, which needs no validation
set: $\mathrm{MSE}\times\FI=1$ marks the point at which the data, not the
model, set the precision.

\subsection{Relation to Other Information-Based Views}

The information bottleneck \cite{tishby2015,shwartz2017} also describes training
in information terms, as a trade-off between compression and prediction. The
view taken here is complementary and, for estimation and detection tasks,
sharper: Fisher information is a \emph{local} functional that can be estimated
from finite samples, and it yields a hard bound on performance rather than a
trade-off curve. Fisher's discriminant \cite{fisher1936} is the
discrete-parameter analogue of the same idea: maximise between-class separation
relative to within-class scatter, which is precisely a statement about the
information available for a decision. All three are read from the same
distribution; they differ in which functional of it they emphasise.

\section{Conclusion}
Seen from the Fisher-information perspective, recognition has two roads and one
ruler. Along the first, the class-conditional
density is modelled explicitly and everything follows in closed form: the MAP
rule, the likelihood-ratio test, the matched filter, the Bayes risk as an
irreducible floor. Along the second, the posterior is parameterised directly and
cross-entropy training provably recovers it, while the hidden layers reshape the
data until a linear read-out can separate the classes. The ruler is the Fisher
information, and it has the same two readings on both roads: the Cram\'er--Rao
bound for estimation, and the matched-filter separation $d'$ with error
$Q(d'/2)$ for decision.

Measured on handwritten digits, the ruler predicts what each road delivers. The
matched filter separates the $45$ class pairs by $d'=3.95$ on average and
delivers $4.05\%$ pairwise error against a predicted $3.97\%$; a small
convolutional network separates them by $d'=6.48$ and delivers $0.28\%$ against
a predicted $0.13\%$. When the Gaussian assumption holds, both roads land on
the same point of the ruler; when it does not, the classical road is blind to
information that the data plainly contain, and the learned road reaches it by
changing the representation. Finally, the ruler can be read inside a network:
after training, the linear Fisher information reaching the output of an
estimation network rises from $0.8\%$ to $96.6\%$ of the input value, its
output depends on the data effectively only through a sufficient statistic, and
its error sits within $1.9\%$ of the Bayes risk.

The classical theory is therefore not displaced by deep learning; it supplies
the scale on which both roads are read. An assumed manifold fixes a ceiling, a
learned one reshapes the representation, and the same Fisher information
measures what either road achieves.

\appendix[Experimental Details]
All experiments run in Python with NumPy, SciPy, scikit-learn and PyTorch on a
single commercial CPU (Intel i9-9880H), with fixed seeds.

\emph{Classification.} MNIST is used as $20\,000$ training and $5\,000$ test
images; the $8\times8$ digits of scikit-learn are split $70/30$ with
stratification. The Gaussian models use the pooled within-class covariance with
equal priors; the per-class covariance model is ridge-regularised
($\lambda=0.1$). The convolutional network has two $5\times5$ convolutional
layers ($16$ and $32$ filters), max pooling, a $64$-unit fully connected layer
and dropout, trained with Adam ($\mathrm{lr}=10^{-3}$, batch $64$) for ten
epochs; it has $46\,730$ parameters and reaches $97.96\%$ on the test split.

\emph{Ruler measurements.} For classification, $d'$ is measured on held-out data
on the statistic the classifier thresholds (matched-filter score or logit
difference), as the difference of the class means divided by the pooled standard
deviation. The one-dimensional experiments use $2\times10^{5}$ samples per
class, half for training; the two-dimensional toys use $2\times10^{4}$ samples
in total, again half for training. The two-dimensional representations are the
penultimate layers of networks with a $64$-unit hidden layer followed by a
two-unit layer. The learned map in the one-dimensional mismatch is a
two-hidden-layer network with $64$ units each.

\emph{Information inside the network.} The estimation experiment follows
Appendix~C~1 and Tables~I--II of \cite{weimar2025}: $d=256$, $\Sigma=I$,
$\boldsymbol{\mu}(\theta)=\theta\mathbf{1}$, $31$ values of $\theta$ with
$2\times10^{4}$ samples each, network $256$--$150$--$100$--$50$--$25$--$1$, Adam
with $\mathrm{lr}=10^{-6}$ and weight decay $0.003$, batch size $128$, $40$
epochs ($12.2$\,min on the machine above); the weight decay and the epoch
budget are our choice. Information is evaluated at
$\theta\in\{-0.03,0,+0.03\}$ with $2\times10^{4}$ samples per value, using the
lifting algorithm with $\Delta d=30$, $\kappa=0.1$, $\gamma=0.05$ and
$\sigma_{\rm noise}=0.01$.

\emph{Two implementation notes.} The bias term of \eqref{eq:lfibias} is printed
in \cite{weimar2025} as $2d/(N_{\rm s}\Delta\theta^{2})$ but implemented in the
released code \cite{weimar2025code} as $2d'/[N_{\rm s}(2\Delta\theta)^{2}]$, a
factor of four apart
because $\Delta\theta$ denotes a half-spacing in one place and a full spacing in
the other; we follow the code. Evaluating the embedding for all three parameter
values at once allocates a $(3,N_{\rm s},d')$ array---$5.4$\,GB at the sample
size of \cite{weimar2025}, $N_{\rm s}=1.5\times10^{5}$, and $d'=756$ in double
precision---which exceeds the memory of a $16$\,GB machine; looping over
$\theta$ is numerically identical and keeps the peak at about $300$\,MB.

\subsection*{Scope of the Reproduction}

Section~\ref{sec:inside} reproduces the Gaussian half of \cite{weimar2025}. The
experimental (imaging) half requires the authors' imaging dataset, and the
early-stopping study of that work uses a wider network
($256$--$1000$--$500$--$300$--$50$--$1$) trained far longer; neither was
attempted. Information is evaluated on $2\times10^{4}$ samples per parameter
value instead of the $1.5\times10^{5}$ of Appendix~C~1 of \cite{weimar2025},
and training runs in single precision; these choices affect the noise level at
the percent level but do not change any conclusion. The absolute scale of the loss curve
differs from Fig.~4(b) of \cite{weimar2025} by roughly a factor of two at
initialisation; the shape of the curve and its plateau agree.


\balance
\end{document}